\pdfoutput=1  % arXiv: PDF figures present; build with pdfLaTeX
\documentclass[9pt,letterpaper]{extarticle}
\usepackage{spconf}
\usepackage[T1]{fontenc}
\usepackage[utf8]{inputenc}
\usepackage{amsmath,amssymb,amsthm}
\usepackage{graphicx}
\usepackage{booktabs}
\usepackage{tikz}         % one overlay, on fig2_results.pdf; see the note there
\usepackage[hidelinks]{hyperref}

\makeatletter
\def\@tablecaptype{table}
\long\def\@makecaption#1#2{%
  \vskip 10pt
  \setbox\@tempboxa\hbox{#1. #2}%
  \ifdim \wd\@tempboxa >\hsize #1. #2\par
  \else \hbox to\hsize{\hfil\box\@tempboxa\hfil}\fi
  \ifx\@captype\@tablecaptype\vskip 4pt\fi}
\makeatother

\makeatletter
\renewcommand{\paragraph}[1]{%
  \par\addvspace{0.5ex}\noindent\textbf{#1}\hskip 0.5em plus 0.2em\ignorespaces}
\makeatother

\graphicspath{{figures/}}

\numberwithin{equation}{section}

\theoremstyle{plain}
\newtheorem{theorem}{Theorem}[section]
\newtheorem{lemma}[theorem]{Lemma}
\newtheorem{corollary}[theorem]{Corollary}
\newtheorem{proposition}[theorem]{Proposition}
\theoremstyle{definition}
\newtheorem{definition}[theorem]{Definition}
\theoremstyle{remark}
\newtheorem{remark}[theorem]{Remark}

\newcommand{\E}{\mathbb{E}}
\newcommand{\Nout}{n_{\mathrm{out}}}

\DeclareMathOperator{\TV}{TV}
\DeclareMathOperator{\Cov}{Cov}
\DeclareMathOperator{\sgn}{sgn}
\DeclareMathOperator*{\argmin}{arg\,min}

\title{Temporal moments at the SNN--ANN interface: what rate readout loses in
event-based vision}

\makeatletter
\gdef\@name{%
{\em Alfaj Uddin Ahmed$^{1,4}$, Shoaib Ahmed Dipu$^{2}$, Md.~Shaown Miah$^{2}$,}\\
{\em Ruhi Sharmin$^{1}$, Kamrul Hasan$^{3}$, Sayeed Shafayet Chowdhury$^{2,*}$}\\}
\makeatother
\address{%
\normalsize $^{1}$Weldon School of Biomedical Engineering, Purdue University, IN, USA\\
\normalsize $^{2}$Department of Computer Science, Luddy School of Informatics, Computing, and Engineering\\
\normalsize Indiana University Indianapolis, IN, USA\\
\normalsize $^{3}$Department of Electrical and Computer Engineering, Tennessee State University, TN, USA\\
\normalsize $^{4}$Elmore Family School of Electrical and Computer Engineering, Purdue University, IN, USA\\
\normalsize \texttt{$^{*}$saychow@iu.edu}}

\begin{document}
\maketitle

\begin{abstract}
Hybrid spiking--analog (SNN--ANN) event-camera pipelines run a spiking front-end in continuous
time and invoke an analog head once per window on \emph{accumulated} spikes. We formalise this
handoff as a finite-dimensional linear sketch of a point process and show that the conventional
choice can discard, in the worst case, exactly what event cameras exist to deliver. A leak-free
integrate-and-fire front-end is \emph{count-determined}, so rate readout can be blind to the
sign of motion: we construct stimuli whose polarity-resolved count images are bit-identical
across opposite directions, and membrane leak opens only a bounded timing channel, at most
$\lambda T+1$ spikes for a neuron conditioned on its own afferent counts. We propose the
\emph{moment handoff} (MoHI), $\varphi_k(t)=(t/T)^k$, with three properties: $K{+}1$ cascaded
leak-free integrators realise it with \emph{no additional interface spikes}; affine time warps
act on it \emph{linearly}, through a triangular representation of $\mathrm{Aff}(1)$, so one
\emph{per-window} normalisation makes the interface speed- and onset-invariant, exactly in
continuous time, up to discretisation in a discrete pipeline; and its truncation error
follows polynomial rather than piecewise-constant approximation, a provable order separation
from binning. Exact-sensor simulations reproduce the theory to machine precision. On
DVS-Gesture, N-MNIST and CIFAR10-DVS, under time warps that retain every event, rate-readout
accuracy varies by $0.000000$ with per-seed-identical predictions, while binned interfaces lose
up to $0.85$ absolute and a frozen training-set whitening of the moment code loses $0.851$.
Interface traffic is identical across interfaces to every printed digit; at matched sketch
width the accuracy ordering is dataset dependent: one win, one loss, one unresolved case.
\end{abstract}


\section{Introduction}\label{sec:intro}

Event cameras report per-pixel log-intensity changes asynchronously with microsecond
latency~\cite{lichtsteiner2008,gallego2022}. Because their output is a stream of binary,
sparse, timestamped events, spiking neural networks (SNNs) are a natural front-end, while
analog networks (ANNs) remain the stronger regressors and classifiers. The resulting
\emph{hybrids} --- a spiking encoder feeding an analog head --- now dominate energy-efficient
event-based optical flow, detection and
segmentation~\cite{lee2020spikeflownet,kugele2021hybrid,kosta2023adaptive,biswas2024halsie}.

Every such architecture contains a design decision that is almost never examined. The spiking
front-end produces spike \emph{trains}; the analog head consumes a \emph{tensor}. Something
must summarise the interface activity over the readout window, and in practice that something
is the spike count, or a handful of uniform time bins. The choice is treated as plumbing.

We argue it is a central design variable, and that the default choice is provably the worst
possible \emph{in the worst case}, while remaining informative on natural data. The
distinction matters and we keep it throughout: our impossibility results are exact statements
about constructed stimulus families, and our real-data results show that natural event
datasets are not adversarial in that sense.

\paragraph{Contributions.}
\begin{enumerate}
\item \textbf{A formalism.} We write the handoff as a linear sketch
$\Phi(S)=(\langle\varphi_1,S\rangle,\dots,\langle\varphi_d,S\rangle)$ of the interface point
process (Section~\ref{sec:setup}), of which spike counts, voxel grids, time surfaces and
learned kernels are instances. The sketch is the entire channel between the two halves of the
network: whatever it fails to separate, no head can recover.

\item \textbf{What rate readout loses.} We prove a charge-conservation identity for
multi-spike integrate-and-fire (IF) dynamics with reset-by-subtraction
(Lemma~\ref{lem:charge}), deduce that a leak-free front-end is \emph{count-determined}
(Corollary~\ref{cor:count}), bound the timing channel that leak opens for a single neuron
(Corollary~\ref{cor:leak}), and construct families on which the polarity-resolved count image
is bit-identical across opposite motion directions, so that every rate-readout hybrid attains
the risk of the constant predictor (Theorem~\ref{thm:blind}). One temporal moment resolves the
same families with a margin independent of the contrast threshold and of the leak
(Proposition~\ref{prop:first}).

\item \textbf{The moment handoff.} We propose $\varphi_k(t)=(t/T)^k$ and show it is realisable
by cascaded leak-free integrators at the cost of $K{+}1$ registers and \emph{no additional
interface spikes} (Lemma~\ref{lem:cost}); that affine time warps act on the moment vector by a
lower-triangular representation of $\mathrm{Aff}(1)$, which makes a per-window normalisation
exactly warp-invariant in continuous time and provably impossible for any binned sketch
(Theorem~\ref{thm:equi}); that front-end equivariance requires leak-freedom
(Proposition~\ref{prop:warp}); and that truncation error follows polynomial rather than
piecewise-constant approximation rates (Theorem~\ref{thm:approx}).

\item \textbf{An honest empirical account.} Four exact-sensor constructions reproduce the
theory to machine precision (Section~\ref{sec:synthetic}). On three real datasets
(Section~\ref{sec:real}) the \emph{mechanism} transfers more exactly than the paper's own
theory claims --- rate readout is bit-exactly invariant to retained-event warps --- while the
\emph{accuracy} advantage does not. We report that negative result, together with two
confounds that bound every accuracy comparison: the conditioning of unnormalised monomial
features, and the operating point of our frozen CIFAR10-DVS front-end.
\end{enumerate}

\paragraph{What this paper does not claim.} We do not claim that moment interfaces are more
accurate than binned ones on natural data; at matched width the ordering is dataset dependent.
We do not claim an energy saving: interface \emph{traffic} is unchanged, but $K{+}1$ registers
and one addition each per channel are additional state and arithmetic. We do not claim that
the synthetic approximation-order separation predicts a real-data accuracy gap; it does not.
We do not claim invariance of rate readout under warps that drop or duplicate events, and
every invariance number we report is restricted to grid cells where retention is exactly one.

\section{Related work}\label{sec:related}

\paragraph{Input encodings for event data.} Average-timestamp
images~\cite{zhu2018evflownet}, time surfaces~\cite{lagorce2017hots,sironi2018hats}, voxel
grids, and learned kernels~\cite{gehrig2019est} are all linear sketches in the sense of
\eqref{eq:sketch}. In particular the first-moment image of Proposition~\ref{prop:first} is
essentially the average-timestamp channel, and the Event Spike Tensor~\cite{gehrig2019est}
subsumes it as a learnable special case. Those works construct \emph{input} encodings for
analog networks, and they are evaluated on downstream accuracy.

\paragraph{What is different here.} Our object is the \emph{internal} SNN--ANN interface,
where the input is already a spike train produced by threshold dynamics, and where the
front-end's own algebra (Corollary~\ref{cor:count}, Proposition~\ref{prop:warp}) determines
what any sketch can convey. The question is not which encoding trains best, but which
functionals of the interface point process are \emph{recoverable at all} given the dynamics
that produced it. Our contribution is accordingly the analysis rather than the feature:
exact impossibility constructions, the group-representation argument that singles out moments
among all sketches, the resulting prescription about leak, and the approximation-order
separation.

\paragraph{Time encoding machines.} The time-encoding
literature~\cite{lazar2004perfect,adam2020multichannel} studies exact recovery of bandlimited
inputs from IF spike times, and establishes conditions under which the map from signal to
spike times is invertible. We ask a complementary question: what can a \emph{truncated,
window-level} functional of those times support for a downstream nonlinear head? Perfect
recovery is not available to a $d$-dimensional sketch with $d$ small, and the interesting
quantity is the induced approximation error (Theorem~\ref{thm:approx}).

\paragraph{Leak and learnable time constants.} Leaky and learnable-time-constant neurons are
widely reported to help on event data~\cite{fang2021plif,kosta2023adaptive}.
Corollary~\ref{cor:leak} is a quantitative form of that observation: leak \emph{is} a timing
channel, and we bound its width. Proposition~\ref{prop:warp} is the counterweight --- the
same leak that opens the channel destroys affine equivariance of the chain --- so the two
results together are an architectural argument, not an endorsement of either choice. Our
real-data leak ablation (Appendix~\ref{app:leak}) shows the accuracy consequence is dataset
dependent and we draw no accuracy prescription from it.

\paragraph{Surrogate-gradient training.} All front-ends are trained with surrogate
gradients~\cite{neftci2019surrogate}. Nothing in our analysis depends on the training method;
the results concern the forward map from events to interface code.

\section{The handoff is a linear sketch}\label{sec:setup}

\paragraph{Sensor.} Pixel $p$ emits an event of polarity $\sigma$ whenever its log-intensity
crosses a multiple of the contrast threshold $\theta$ relative to the level last emitted:
level-crossing sampling with
reset-by-subtraction~\cite{lichtsteiner2008,miskowicz2018,moser2019quasi}, with counting
processes $n_p^\sigma(t)$.

\paragraph{Front-end.} A feedforward network of IF neurons with membrane $V$, leak
$\lambda\ge0$, threshold $\vartheta$, and non-negative weights $w_m$:
\begin{equation}\label{eq:lif}
\dot V=-\lambda V+\sum_m w_m s_m(t),
\end{equation}
emitting $k=\lfloor V/\vartheta\rfloor$ spikes and setting $V\leftarrow V-k\vartheta$ whenever
$V\ge\vartheta$. This \emph{modular} reset is the continuous-time form of
reset-by-subtraction~\cite{rueckauer2017} and coincides with single-spike reset when
$\max_m w_m\le\vartheta$. Throughout, $V(0)=0$.

\paragraph{Interface.} Fix a layer boundary; the interface carries $C$ spike trains $S_c$ on
the readout window $[0,T]$. The head $g$ is invoked once per window on
\begin{equation}\label{eq:sketch}
\Phi(S_c)=\big(\langle\varphi_1,S_c\rangle,\dots,\langle\varphi_d,S_c\rangle\big),
\qquad \langle\varphi,S_c\rangle=\sum_i\varphi(t_{c,i}),
\end{equation}
with $\hat y=g(\Phi(S_1),\dots,\Phi(S_C))$. Rate readout is $d=1$, $\varphi_1\equiv1$; a
$B$-bin voxel grid uses $\varphi_b=\mathbf{1}_{I_b}$ on a uniform partition; a time surface
uses $\varphi(t)=e^{-(T-t)/\tau}$; EST~\cite{gehrig2019est} learns $\varphi$. We call $d$ the
\emph{sketch width} and report it for every comparison, so that no interface is credited for
simply having more numbers.

\begin{remark}[The sketch is the whole channel]
Because $g$ sees only $\Phi$, any two interface realisations with the same sketch are
indistinguishable to the entire downstream network, whatever its capacity. All impossibility
statements below are therefore statements about $\Phi$ alone and hold for any head.
\end{remark}

\begin{figure}[t]
\centering
\includegraphics[width=\columnwidth]{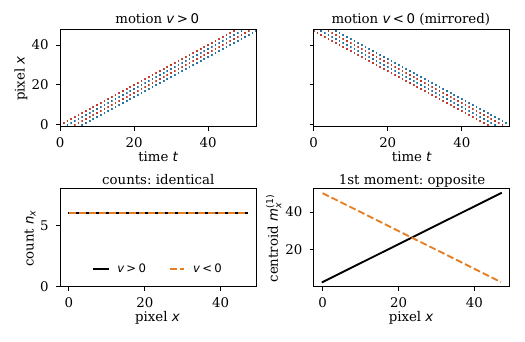}
\caption{The ambiguity of Theorem~\ref{thm:blind}. Top: event rasters (red ON, blue OFF) for a
translating staircase scene and its spatial mirror. Bottom left: the per-pixel count images
are \emph{identical} (maximum deviation $0$, verified to machine precision). Bottom right: the
first temporal moments have opposite spatial gradients, whose sign is the direction and whose
magnitude is $1/v$.}
\label{fig:amb}
\end{figure}

\section{Theoretical analysis of rate readout}\label{sec:loses}

\subsection{Charge conservation and count determinism}

\begin{lemma}[Charge conservation]\label{lem:charge}
For \eqref{eq:lif} with $V(0)=0$, $\lambda\ge0$ and $w_m\ge0$,
\begin{equation}\label{eq:cons}
\vartheta\,\Nout(T)=\sum_m w_m n_m(T)-V(T)-\lambda\!\int_0^T\!\! V(t)\,dt,
\end{equation}
and $0\le V(t)<\vartheta$ for all $t\in[0,T]$.
\end{lemma}

\begin{proof}
Integrating \eqref{eq:lif} over $[0,T]$ accumulates the total afferent charge
$\sum_m w_m n_m(T)$, subtracts $\vartheta$ per emitted spike and subtracts the leaked charge
$\lambda\int_0^T V$, leaving $V(T)$; rearranging gives \eqref{eq:cons}. For the invariant:
$V$ starts at $0$, jumps are non-negative, the continuous drift $-\lambda V$ cannot take $V$
below $0$, and the modular reset subtracts $\lfloor V/\vartheta\rfloor\vartheta\le V$; after
any reset $V<\vartheta$ by definition of the floor, and between arrivals $V$ is
non-increasing.
\end{proof}

\begin{corollary}[Count determinism]\label{cor:count}
If $\lambda=0$ then
$\Nout(T)=\big\lfloor \sum_m w_m n_m(T)/\vartheta\big\rfloor$, a function of afferent
\emph{counts} alone, independent of all spike timings. By induction over a feedforward
directed acyclic graph, the interface count vector of a leak-free IF front-end is a
deterministic function of the input event counts.
\end{corollary}

\begin{proof}
At $\lambda=0$, \eqref{eq:cons} gives
$\vartheta\Nout(T)=\sum_m w_m n_m(T)-V(T)$ with $V(T)\in[0,\vartheta)$ by the invariant, so
$\Nout(T)$ is the integer part of $\sum_m w_m n_m(T)/\vartheta$. For the induction, order the
DAG topologically: layer-$0$ counts are the input counts by hypothesis, and if every afferent
count of a neuron is a function of the input counts then so is its own count, by the displayed
formula. The interface count vector is a sub-vector of the resulting assignment.
\end{proof}

\begin{corollary}[Leak budget, single neuron]\label{cor:leak}
Fix one neuron obeying \eqref{eq:lif} with $\lambda>0$ and let its afferent counts
$n_m(T)$ be given. Then
\begin{equation}\label{eq:leakbound}
\Big|\Nout(T)-\Big\lfloor\sum_m w_m n_m(T)/\vartheta\Big\rfloor\Big|\le\lambda T+1 .
\end{equation}
Consequently, conditioned on its afferent counts, that neuron's output count carries at most
$\log_2(\lambda T+2)$ bits about afferent timing, and a \emph{single layer} of $C$ such
neurons driven directly by the sensor carries at most $C\log_2(\lambda T+2)$ bits about input
timing.
\end{corollary}

\begin{proof}
By Lemma~\ref{lem:charge}, $0\le\int_0^T V\le\vartheta T$, so the leaked charge costs at most
$\lambda T$ spikes, and $V(T)/\vartheta\in[0,1)$ contributes the $+1$. Given the afferent
counts, $\Nout(T)$ therefore takes at most $\lambda T+2$ values, bounding its conditional
entropy by $\log_2(\lambda T+2)$; the layer bound is subadditivity of entropy over the $C$
coordinates, which applies because each neuron in the layer is conditioned on the same given
input counts.
\end{proof}

\begin{remark}[Depth is not covered by Corollary~\ref{cor:leak}]\label{rem:depth}
The bound \eqref{eq:leakbound} is conditional on the afferent counts of the neuron in
question. In a network of depth $L>1$ with $\lambda>0$ the hidden counts are themselves
perturbed by leak, so the hypothesis of the corollary fails at layers $\ge 2$ and the
deviations compose: a unit change in a presynaptic count changes the afferent charge by
$w_m$, which can change the postsynaptic count. We therefore state
Corollary~\ref{cor:leak} for one neuron and for one sensor-driven layer only. A depth-$L$
statement requires a Lipschitz-in-counts argument for the layer map and is left open; the
ICASSP version of this work stated the $C\log_2(\lambda T+2)$ bound for the interface of a
general front-end, which is not supported by the proof above. Nothing else in the paper
depends on the deep case: Corollary~\ref{cor:count}, which \emph{does} compose exactly by
induction, is what Theorem~\ref{thm:blind} uses.
\end{remark}

Corollary~\ref{cor:leak} is the quantitative form of a widely reported observation: leaky and
learnable-time-constant neurons help on event data~\cite{fang2021plif,kosta2023adaptive}. Leak
is a timing channel, but a narrow one, and by Proposition~\ref{prop:warp} it is bought at the
cost of equivariance.

\subsection{Rate-readout blindness}

\begin{theorem}[Rate-readout blindness]\label{thm:blind}
\textbf{(a) Exact construction.} Let a staircase log-intensity profile with edge amplitudes
$a_1,\dots,a_J\in\theta\mathbb{Z}\setminus\{0\}$, $\sum_j a_j=0$, at depths
$d_1<\dots<d_J$, translate at speed $v$ across $X$ pixels, with $T$ covering the traversal;
realise the two motion directions by the scene and its spatial mirror. Then every pixel emits
exactly $|a_j|/\theta$ events of polarity $\sgn(a_j)$ per edge, so the polarity-resolved count
image is \emph{identical} for all $J!$ depth permutations and both directions. Hence, for a
leak-free IF front-end, the interface count vector is identical across these $2\cdot J!$
classes and every rate-readout hybrid attains the risk of the constant predictor. This is
unchanged by (i) arbitrary per-pixel threshold mismatch $\theta_p$ with
$a_j\in\theta_p\mathbb{Z}$, (ii) any refractory period below the inter-edge interval, and
(iii) any direction-independent background activity.

\textbf{(b) General reversal invariance.} Let a static scene translate rigidly and let $g_p$
be the log-intensity trace at pixel $p$, with $S_p$ maximal monotone segments. Under
$v\mapsto-v$, $g_p(t)\mapsto g_p(T-t)$, and the level-crossing counts obey
\begin{equation}
\big|n_p(v)-n_p(-v)\big|\le S_p \quad\text{(polarity-pooled)},
\end{equation}
and, if the excursion is \emph{closed} ($g_p(T)=g_p(0)$), the same bound holds per polarity.
The sign of motion therefore reaches the count image only through a quantisation-phase term of
at most one event per pixel per monotone segment, of relative size
$O(S_p/n_p)=O(\theta)$.
\end{theorem}

\begin{proof}
(a) Since $a_j$ is an exact multiple of the local threshold, edge $j$ sweeps
$|a_j|/\theta_p$ lattice levels at pixel $p$ whatever phase is carried in, so the per-polarity
count is $\sum_j|a_j|\mathbf{1}[\sgn(a_j)=\sigma]/\theta_p$, independent of the permutation
and of the direction, which alter only the \emph{times} $t_j(x)=(x+d_j)/v$ versus
$(X\!-\!1\!-\!x+d_j)/v$. Corollary~\ref{cor:count} propagates the identity to the interface,
so $\hat y$ is constant across classes; none of (i)--(iii) distinguishes them. Condition
$\sum_j a_j=0$ ensures the profile returns to its initial level, so no net level offset
accumulates across the traversal.

(b) On a maximal monotone segment with endpoints $\alpha,\beta$, the reset-by-subtraction
sampler emits exactly the number of lattice points of $\{\mathrm{ref}+j\theta\}$ in the open
interval between $\alpha$ and $\beta$, which is $\lfloor|\beta-\alpha|/\theta\rfloor$ or that
plus one, depending on the carried-in phase $\mathrm{ref}$. Time reversal preserves the
multiset of segment spans $\{|\beta-\alpha|\}$ and only alters the phases, giving at most one
event of discrepancy per segment. Reversal exchanges upward and downward crossings, so ON and
OFF counts swap; closure forces the total upward and downward spans to be equal, hence
$n_p^{+}=n_p^{-}$ up to the same phase terms, and the per-polarity bound follows.
\end{proof}

\begin{corollary}[Total-variation limit of the count image]\label{cor:axis}
As $\theta\to0$ the polarity-pooled count image converges to $\theta^{-1}\TV_p$, the
total-variation image, which is invariant under $v\mapsto-v$. Hence the count image itself
carries the motion \emph{axis} but, to $O(\theta)$, not its \emph{sign}.
\end{corollary}

\begin{remark}[What Corollary~\ref{cor:axis} does not say]\label{rem:ceiling}
The ICASSP version continued from this limit to an accuracy statement: that on a $2D$-way
direction task with $D$ antipodal pairs a rate-readout hybrid attains accuracy at most
$1/2+O(1/\bar n)$. That step does not follow from the convergence alone. An accuracy ceiling
requires an observation model linking counts to labels, which neither
Corollary~\ref{cor:count} nor Theorem~\ref{thm:blind} supplies: if the two classes produce
\emph{deterministic} count vectors $N$ and $N+1$, the total variation between the induced
label-conditional distributions is $1$ and the Bayes accuracy is $1$, however close the two
count images are in relative terms. We therefore retain the exact ambiguity result of
Theorem~\ref{thm:blind}(a), which carries the information claim and needs no observation
model, and omit the distribution-dependent accuracy ceiling. The empirical consequence is
visible in Figure~\ref{fig:res}(d) and is reported there as a measured trend, not as a bound.
\end{remark}

\begin{proposition}[First moment suffices]\label{prop:first}
In the setting of Theorem~\ref{thm:blind}(a) the per-pixel centroid is $\mu_x=(x+\bar d)/v$
forward and $(X\!-\!1\!-\!x+\bar d)/v$ mirrored, so $\partial_x\mu=\pm1/v$: its sign gives the
direction and its magnitude the speed, with margin $2(X\!-\!1)/v$ independent of $\theta$ and
of $\lambda$. For a locally planar traversal, $\nabla_p\mu=v/\|v\|^2$.
\end{proposition}

\begin{proof}
Each pixel's events for edge $j$ occur at the single time $t_j(x)$, with multiplicity
$|a_j|/\theta_p$ which is equal for the two directions, so the count-weighted centroid is the
weighted mean of $\{t_j(x)\}$, namely $(x+\bar d)/v$ with
$\bar d=\sum_j |a_j| d_j/\sum_j |a_j|$, and $(X-1-x+\bar d)/v$ for the mirror. The margin is
the difference of the two centroids at the extreme pixels. Independence from $\lambda$ holds
because the centroid is computed from interface spike times, which by
Proposition~\ref{prop:warp} are input arrival times whenever $\lambda=0$, and for $\lambda>0$
the construction places all of an edge's events at one instant, so no reordering occurs.
\end{proof}

\section{The moment handoff interface}\label{sec:moments}

\begin{definition}[MoHI]\label{def:mohi}
The order-$K$ \emph{moment handoff interface (MoHI)} uses $\varphi_k(t)=(t/T)^k$, $k=0,\dots,K$, i.e.
$m_c^{(k)}=\sum_i (t_{c,i}/T)^k$ in \eqref{eq:sketch}. Order $0$ is rate readout, and the
sketch width is $K+1$.
\end{definition}

\begin{lemma}[Realisability and cost]\label{lem:cost}
By the Cauchy formula for repeated integration, a cascade of $k{+}1$ leak-free integrators
driven by $S_c$ outputs $\int_0^T\frac{(T-s)^k}{k!}\,dS_c(s)$ at time $T$, i.e.\ the $k$th
moment about $T$; these are related to $\{m^{(j)}\}_{j\le k}$ by an invertible triangular
binomial map. Hence MoHI of order $K$ costs $K{+}1$ registers and one addition each per
channel, uses only the accumulate primitive the neuron already has, and emits \emph{no
additional spikes}.
\end{lemma}

\begin{remark}[Cost accounting]\label{rem:cost}
Spike communication, not local state update, dominates energy on neuromorphic
substrates~\cite{davies2018loihi}, so MoHI widens the interface \emph{tensor} without widening
the interface \emph{traffic}; Section~\ref{sec:real} verifies that the measured traffic is
identical to every printed digit across all interfaces. This is not a claim of lower energy.
The $K{+}1$ registers and their additions are real state and real arithmetic, and on a
substrate where memory, not communication, is the bottleneck the accounting would differ.
\end{remark}

\begin{theorem}[Affine time equivariance]\label{thm:equi}
Write $\beta=b/T$ for the offset in units of the window, so that a reparametrisation
$t\mapsto at+b$ with $a>0$ acts on normalised time by $t/T\mapsto a(t/T)+\beta$. Then
\begin{equation}\label{eq:rep}
m'^{(k)}=\sum_{j=0}^{k}\binom{k}{j}a^{j}\beta^{\,k-j}m^{(j)},
\end{equation}
so $M_K=(m^{(0)},\dots,m^{(K)})$ carries a $(K{+}1)$-dimensional lower-triangular
representation $\rho_K$ of the affine group $\mathrm{Aff}(1)$. Consequently:

\emph{(i)} a time warp acts \emph{linearly} on the interface code, and the \emph{same} matrix
$\rho_K(a,\beta)^{-1}$ inverts it in every channel simultaneously, so a single linear layer of
the head can represent the exact inverse warp;

\emph{(ii)} estimating $(\hat a,\hat\beta)$ \emph{per window}, from that window's own pooled
interface population (its temporal standard deviation and centroid), applying
$\rho_K(\hat a,\hat\beta)^{-1}$, and then dividing by that window's mean count, yields features
exactly invariant to $(a,\beta)$ and to a global scaling of event rate, provided that window
contains at least two distinct interface timestamps so that the pooled standard deviation is
non-zero, and at least one spike so the mean count is non-zero. The estimator must be per
window: fitting $(\hat a,\hat\beta)$ once on the training population freezes the transform
while the test data moves, and destroys the invariance (Section~\ref{sec:real});

\emph{(iii)} the $B$-bin sketch admits no such map. Indeed $S=\delta_{0.1}+\delta_{0.4}$ and
$S'=\delta_{0.2}+\delta_{0.3}$ have the same $2$-bin histogram on $[0,1]$, namely $(2,0)$,
but after $t\mapsto t+0.3$ their histograms are $(1,1)$ and $(0,2)$; so no function of the
histogram can implement the warp.
\end{theorem}

\begin{proof}
Equation~\eqref{eq:rep} is the binomial expansion of
$\sum_i\big(a(t_i/T)+\beta\big)^k$, and
$\rho_K(a_2,\beta_2)\rho_K(a_1,\beta_1)=\rho_K(a_2a_1,a_2\beta_1+\beta_2)$ verifies the
homomorphism; triangularity with diagonal $a^k\neq0$ gives invertibility. Part (i) is
immediate since $\rho_K$ does not depend on the channel. For (ii), the per-window centroid and
standard deviation transform as $\beta\mapsto a\beta+\beta_0$ and $a\mapsto a\,\hat a$, so
$\rho_K(\hat a,\hat\beta)^{-1}M_K$ is a fixed function of the warp-free code; dividing by that
window's count removes rate gain because every $\varphi_k$ is homogeneous of degree one in
$S$. The two non-degeneracy conditions are exactly what makes $\hat a>0$ and the division
admissible. Part (iii) is the displayed counterexample.
\end{proof}

\begin{remark}[Normalisation convention]\label{rem:beta}
The ICASSP version wrote \eqref{eq:rep} with $b^{k-j}$ in place of $\beta^{k-j}$, with the
parenthetical ``after the fixed rescaling by $T$''. With $\varphi_k(t)=(t/T)^k$ the exponent
must carry the normalised offset $\beta=b/T$, since $\sum_i((at_i+b)/T)^k$ expands in powers
of $b/T$. The correction is notational, the representation and all its consequences are
unchanged, and we make $\beta$ explicit to avoid a dimensional inconsistency in
\eqref{eq:rep}.
\end{remark}

\begin{remark}[Discretisation]\label{rem:disc}
Theorem~\ref{thm:equi}(ii) is exact in continuous time. A pipeline that accumulates the window
into $S$ fixed steps realises it only approximately, since a warp moves events between steps;
with finitely many spikes $(\hat a,\hat\beta)$ also carries an $O(n^{-1/2})$ estimation error.
Both error sources are measurable and both are present in our implementation at $S=48$:
Section~\ref{sec:real} reports residual accuracy ranges of $0.0025$ (N-MNIST) and $0.0093$
(CIFAR10-DVS) over the retained-event warp grid, against exactly $0$ for rate readout. We keep
the two statements separate throughout: \emph{exact} refers only to the continuous-time
algebra, and every number we report for a discretised pipeline is a measurement.
\end{remark}

\begin{proposition}[Equivariance of the front-end]\label{prop:warp}
A leak-free IF front-end \emph{commutes} with time warping: its output spike times are the
warped input spike times and its output counts are unchanged. A leaky front-end does not, since
$\lambda$ fixes an absolute time scale; for a single neuron whose afferent charge the warp
leaves unchanged, Lemma~\ref{lem:charge} gives a count change of at most
$\lambda T|1-a^{-1}|+1$.
\end{proposition}

\begin{proof}
At $\lambda=0$ the membrane is a pure accumulator, so by Corollary~\ref{cor:count} all state
depends on the input only through the \emph{ordered} arrival sequence, which an increasing
affine map preserves; output spikes occur at input arrival times and are therefore warped
copies. The leaky bound follows by applying \eqref{eq:cons} in both time bases, where
$\int V\,dt$ scales by $a$, under the stated hypotheses: one neuron, non-negative weights,
modular reset, constant $\lambda\ge0$, the invariant $0\le V<\vartheta$ of
Lemma~\ref{lem:charge}, and afferent charge preserved by the warp.
\end{proof}

Theorem~\ref{thm:equi} and Proposition~\ref{prop:warp} give an architectural prescription:
keep the spiking front-end leak-free so the \emph{chain} is warp-equivariant, and place the
timing sensitivity in the moment interface, where warps are linear and can be normalised away.
The prescription is about equivariance only. Appendix~\ref{app:leak} shows that the accuracy
consequence of leak is dataset dependent, and we draw no accuracy prescription from it.

\begin{theorem}[Truncation error and separation from binning]\label{thm:approx}
Let the interface carry a normalised spike measure $\nu$ on $[0,T]$ and let the downstream
computation depend on it through a read-out functional $y=\int f\,d\nu$, $f\in C[0,T]$.

\emph{(i)} If $\nu,\nu'$ agree in all moments up to order $K$ then
$|\int f\,d\nu-\int f\,d\nu'|\le 2E_K(f)_\infty$, with
$E_K(f)_\infty=\inf_{\deg P\le K}\|f-P\|_\infty$.

\emph{(ii)} Hence the order-$K$ moment sketch resolves $y$ to $O(\omega(f;T/K))$ for
Lipschitz $f$ (Jackson), to
\begin{equation*}
\frac{(T/2)^{K+1}\,\|f^{(K+1)}\|_\infty}{2^{K}(K{+}1)!}
\end{equation*}
for $f\in C^{K+1}$, and geometrically for analytic
$f$~\cite{trefethen2013,devore1993}.

\emph{(iii)} The $B$-bin sketch instead incurs the piecewise-constant approximation error of
$f$, which is $\Theta(T\|f'\|_\infty/B)$ whenever $f'$ is bounded away from zero somewhere ---
first order in the sketch width \emph{regardless of the smoothness of $f$}. For $f$ of bounded
variation with jumps the ordering reverses.

\emph{(iv)} If the head $g$ is $L$-Lipschitz the induced prediction error is at most $L$ times
the sketch error. If $g\in C^2$, then \emph{for a single channel} the gap between
pool-then-map and map-then-pool is
$\tfrac12 g''(\bar\varphi)\,\sigma^2_T+o(\sigma^2_T)$, where $\sigma^2_T$ is that channel's
within-window temporal variance --- exactly what the order-two moment supplies.
\end{theorem}

\begin{proof}
(i) For any $P$ with $\deg P\le K$ we have $\int P\,d\nu=\int P\,d\nu'$, since the moments up
to $K$ (including the masses) agree; therefore
$|\int f\,d(\nu-\nu')|=|\int(f-P)\,d(\nu-\nu')|\le\|f-P\|_\infty(|\nu|+|\nu'|)=2\|f-P\|_\infty$.
Take the infimum over $P$. Parts (ii)--(iii) are the classical polynomial and
piecewise-constant approximation rates. Part (iv) is a second-order Taylor expansion of $g$
about the window mean of the single channel in question.
\end{proof}

\begin{remark}[Why (iv) is stated per channel]\label{rem:cov}
A multi-channel version of (iv) would involve
$\tfrac12\langle\nabla^2 g,\Sigma_T\rangle$ with $\Sigma_T$ the full \emph{cross-channel}
covariance of the interface code, and the ICASSP version stated it that way, adding that this
is ``exactly what moments of order two supply''. Marginal temporal moments do not determine
cross-channel activity covariance. For a two-channel counterexample on an $8$-step window,
take occupancy patterns $A=\{0,3,5,6\}$ and $B=\{1,2,4,7\}$: both have four occupied steps and
identical first and second marginal moments, yet pairing a channel with $A$ against a channel
with $A$ gives activity covariance $+0.25$ while pairing $A$ against $B$ gives $-0.25$. We
therefore state (iv) per channel, where the second moment does supply the required variance,
and claim nothing about covariance between channels.
\end{remark}

\begin{remark}[Spike budget and the useful order]\label{rem:budget}
With $n$ spikes per channel the empirical moments are averages over the realised timestamps.
For a fixed count $n$ and timestamps drawn i.i.d.\ from $\nu$,
\begin{equation}\label{eq:cov}
\Cov\big(m^{(i)},m^{(j)}\big)
=\frac{\E[\varphi_i\varphi_j]-\E[\varphi_i]\,\E[\varphi_j]}{n},
\end{equation}
so the attainable error has a floor of order $\|f\|/\sqrt n$ and the useful order is
\begin{equation}\label{eq:kstar}
K^\star(n)=\argmin_K\big\{E_K(f)+c_K n^{-1/2}\big\}.
\end{equation}
We present the resulting \emph{logarithmic moment-order scaling as a heuristic guided by this
approximation--\allowbreak estimation trade-off}, and state the condition under which it is a theorem: a
sufficient hypothesis for $K^\star(n)=\Theta(\log n)$ is two-sided geometric growth of the
estimation penalty, $c_1\rho_1^K\le c_K\le c_2\rho_2^K$ with $\rho_1>1$. An upper bound alone
leaves in scope the degenerate case of bounded $c_K$, in which $K^\star$ runs to whatever
cap the architecture imposes rather than growing like $\log n$. We have not established the
two-sided condition for our bases, and our measurements do not establish it either: the
per-step growth of the design-matrix condition number is not constant within a basis and
spans four orders of magnitude across bases (Appendix~\ref{app:order}). The ICASSP version
asserted $\Theta(\log n)$ for analytic $f$ without this hypothesis, and gave \eqref{eq:cov}
without the mean-product term; both are corrected here.
\end{remark}

\section{Synthetic experiments: exact-sensor constructions}\label{sec:synthetic}

Experiments in this section are designed to \emph{falsify} the theory rather than to chase
benchmarks. They run an exact level-crossing sensor model, so every prediction that is exact
in the theory can be checked to machine precision. All front-ends use non-negative local
kernels and modular reset, and all interfaces share one head (one hidden layer, $64$--$128$
units); sketch width is reported so comparisons are at matched dimension. The constructions
reproduce on a single CPU core.

\begin{figure*}[t]
\centering
% The panel-(c) sub-title inside fig2_results.pdf reads "sketch (Thm. 3)", a
% theorem number from an earlier draft; the statement is Theorem~\ref{thm:approx}
% here. The script that generated this figure is not in the repository, so the
% stale number is covered over and the sub-title redrawn. Nothing else in the
% figure is touched, and the caption below carries the correct reference.
\begin{tikzpicture}
\node[anchor=south west,inner sep=0pt,outer sep=0pt] (f2) at (0,0)
     {\includegraphics[width=\textwidth]{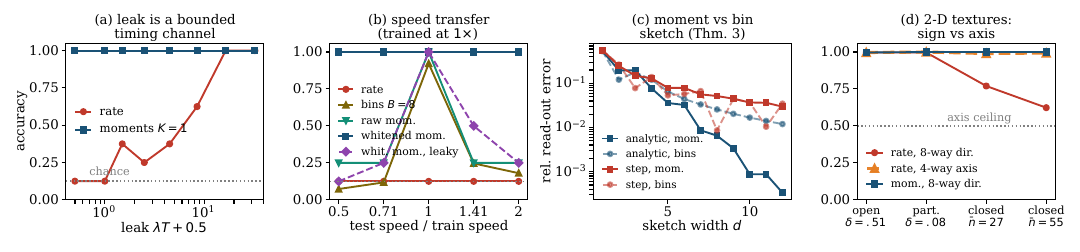}};
\begin{scope}[x={(f2.south east)},y={(f2.north west)}]
  % measured from a 300 dpi render: the stale sub-title occupies y 0.841-0.887,
  % the panel's top spine ends at 0.831 and the first title line starts at 0.897
  \fill[white] (0.573,0.8340) rectangle (0.707,0.8920);
  \node[anchor=base,inner sep=0pt] at (0.6415,0.8479)
       {\sffamily\fontsize{6.0}{6.6}\selectfont sketch};
\end{scope}
\end{tikzpicture}
\caption{\textbf{Exact-sensor simulation.} (a) Rate readout is at chance for $\lambda=0$ and
gains accuracy only as the leak channel of Corollary~\ref{cor:leak} opens; the measured
deviation of the interface count vector never exceeded the bound $\lambda T+1$
(Table~\ref{tab:exp1}). (b) Trained at one speed, tested across a $4\times$ range (Exp.~2):
per-window canonicalised moments are exact in this continuous-time setting, everything else
collapses, and the leaky front-end destroys the invariance as
Proposition~\ref{prop:warp} predicts. (c) Optimal linear read-out error versus sketch width
(Exp.~3): the polynomial versus piecewise-constant separation of
Theorem~\ref{thm:approx}, including its reversal for a step functional. (d) 2-D textures
(Exp.~4): as excursions close ($\delta\!\to\!0$) and per-pixel counts grow, rate readout loses
the motion \emph{sign} while retaining the \emph{axis}, approaching the total-variation limit
of Corollary~\ref{cor:axis}. The real-data counterpart is Figure~\ref{fig:real}.}
\label{fig:res}
\end{figure*}

\subsection{Exp.~1: exact ambiguity and the leak budget}

The $8$-class construction of Theorem~\ref{thm:blind}(a) uses $J{=}4$ amplitudes
$\{+2,-1,+1,-2\}\theta$, $4$ depth permutations, $2$ directions and $X{=}48$ pixels. Input and
interface count images agree to machine precision ($0.0$ maximum deviation). In
Table~\ref{tab:exp1} rate readout sits at $0.125\pm0.000$, exactly chance, while one extra
moment, at the \emph{same} width as two bins, is perfect. The leak sweep reproduces
Corollary~\ref{cor:leak}: accuracy leaves chance only as $\lambda T$ grows, the count deviation
never exceeds $\lambda T+1$, and interface spikes fall from $8.2$ to $5.5$ per channel, so the
leak channel is paid for in discarded charge.

\begin{table}[t]
\centering\footnotesize
\caption{Exp.~1. Left: accuracy on the provably count-ambiguous 8-class task (chance $0.125$),
mean$\pm$std over 3 seeds; $C{=}16$ interface channels. Right: leak sweep, with the measured
deviation of the interface count vector against the bound of Corollary~\ref{cor:leak}.}
\label{tab:exp1}
\begin{tabular}{@{}lcc@{\hskip 10pt}ccc@{}}
\toprule
interface & width & accuracy & $\lambda T$ & rate acc. & $|\Delta n|$ / bound \\
\midrule
rate                & 16 & $0.125\pm0.000$ & $0$    & $0.125$ & $0$ / $1$ \\
bins $B{=}2$        & 32 & $0.750\pm0.204$ & $0.5$  & $0.125$ & $0$ / $1.5$ \\
bins $B{=}4$        & 64 & $1.000\pm0.000$ & $1$    & $0.375$ & $1$ / $2$ \\
moments $K{=}1$     & 32 & $1.000\pm0.000$ & $4$    & $0.375$ & $1$ / $5$ \\
moments $K{=}3$     & 64 & $1.000\pm0.000$ & $8$    & $0.625$ & $1$ / $9$ \\
whitened $K{=}3$    & 64 & $1.000\pm0.000$ & $32$   & $1.000$ & $2$ / $33$ \\
\bottomrule
\end{tabular}
\end{table}

\subsection{Exp.~2: speed transfer}

The head is trained at a single speed with random onset and tested over $0.5$--$2\times$, with
a fixed window long enough to avoid truncation, so the only change is an affine
reparametrisation. Whitened moments change by $0.0$ (machine precision) under an exact
$2\times$ warp, against $1.4\times10^{-1}$ for raw moments, and transfer perfectly ($1.000$ at
every speed). Bins with $B{=}8$ reach $0.921$ at the trained speed but $0.073$ at $0.5\times$;
raw moments give $1.000$ and $0.250$. Replacing the front-end by a leaky one
($\lambda T{=}16$) destroys the invariance of the whitened code ($1.000\to0.25$), confirming
Proposition~\ref{prop:warp}: equivariance is a property of the chain, not of the sketch alone.
Because this simulation is in continuous time, ``exact'' here is literal; the discretised
counterpart in Section~\ref{sec:real} is not exact and is reported as a measurement.

\subsection{Exp.~3: approximation order}

Without training we compute in closed form the error of the optimal linear estimator of
$\int f\,d\nu$ from a width-$d$ sketch over a Fourier ensemble of intensity profiles; it
equals the ensemble-weighted distance from $f$ to the sketch span and so measures
Theorem~\ref{thm:approx} directly. For analytic $f=e^{\sin2\pi t}$ the moment error falls from
$5.4\times10^{-1}$ to $3.3\times10^{-4}$ over $d\le12$ while binning stalls at
$1.2\times10^{-2}$, a $36\times$ gap in \emph{approximation error} at equal width; for a step
functional the ordering reverses, as predicted.

This $36\times$ figure is a closed-form property of a Fourier ensemble and a chosen
functional. It is \emph{not} an accuracy prediction, and Section~\ref{sec:real} finds no
accuracy gap of that kind on real data. We state it here and nowhere else.

\subsection{Exp.~4: 2-D textures}

Digit textures translating across a simulated $20\times20$ level-crossing sensor reproduce
Theorem~\ref{thm:blind}(b): as excursions close, the relative $L_1$ count-image change under
$v\mapsto-v$ follows the predicted $O(1/\bar n)$ law, measuring $0.039$, $0.021$ and $0.013$
at $\bar n=13,27,55$ (Figure~\ref{fig:res}d). With open excursions ($\delta{=}0.51$) the same
quantity is $1.03$, two orders of magnitude larger, which is the control. The accompanying
accuracy trend --- rate readout retaining the $4$-way axis task while degrading on the $8$-way
direction task as $\bar n$ grows --- is reported as a measured trend and not as an instance of
a bound, for the reason given in Remark~\ref{rem:ceiling}.

\section{Real event data}\label{sec:real}

We test what transfers on three event datasets: DVS-Gesture~\cite{amir2017dvsgesture},
N-MNIST~\cite{orchard2015nmnist} and CIFAR10-DVS~\cite{li2017cifar10dvs}. For each, one
leak-free multi-spike IF front end is pretrained per seed and then \emph{frozen}; every
interface trains only the same small head on the \emph{same} frozen spike trains, so the SNN
stage is held fixed. Checkpoints are selected on validation only and the official test split
is read once per run. Three seeds, \texttt{count} encoding, fp32. The suite is 230 GPU jobs,
approximately $55$ GPU-hours, with zero failed jobs, on a single machine and a single
torch/CUDA build, so no results are pooled across hardware.

\paragraph{The three suites are not identically parameterised.} Table~\ref{tab:settings}
states the differences, which the ICASSP version carried only in a table caption.
CIFAR10-DVS's channel widths and target rate were chosen by a validation-only ablation with a
predeclared selection rule and no test data seen.

\begin{table}[t]
\centering\small
\caption{Per-dataset settings. The suites share the protocol (one frozen front end per seed,
one head per interface, validation-only checkpoint selection, test split read once) but not
the hyperparameters.}
\label{tab:settings}
\begin{tabular}{@{}lccc@{}}
\toprule
 & DVS-Gesture & N-MNIST & CIFAR10-DVS \\
\midrule
classes / chance        & 11 / $0.091$ & 10 / $0.100$ & 10 / $0.100$ \\
epochs, batch           & 60, 64 & 40, 256 & 30, 32 \\
window scale            & 2.8 & 3.4 & 3.4 \\
front-end channels      & 24/48/96 & 24/48/96 & 32/64/128 \\
target spike rate       & 0.05 & 0.05 & 0.10 \\
\bottomrule
\end{tabular}
\end{table}

\paragraph{Two estimators, kept distinct.} Theorem~\ref{thm:equi}(ii) admits two readings and
we implement both, naming them throughout:
\begin{itemize}
\item \textbf{per-window canonicalisation} (\emph{sample-canon.}): $(\hat a,\hat\beta)$
estimated per window at test time;
\item \textbf{frozen training-set whitening} (\emph{global-whit.}): $(\hat a,\hat\beta)$
estimated once on the training population and frozen.
\end{itemize}
This distinction is not cosmetic; it is the most consequential empirical finding below.

\subsection{Invariance transfers exactly}

\begin{figure*}[t]
\centering
\includegraphics[width=\textwidth]{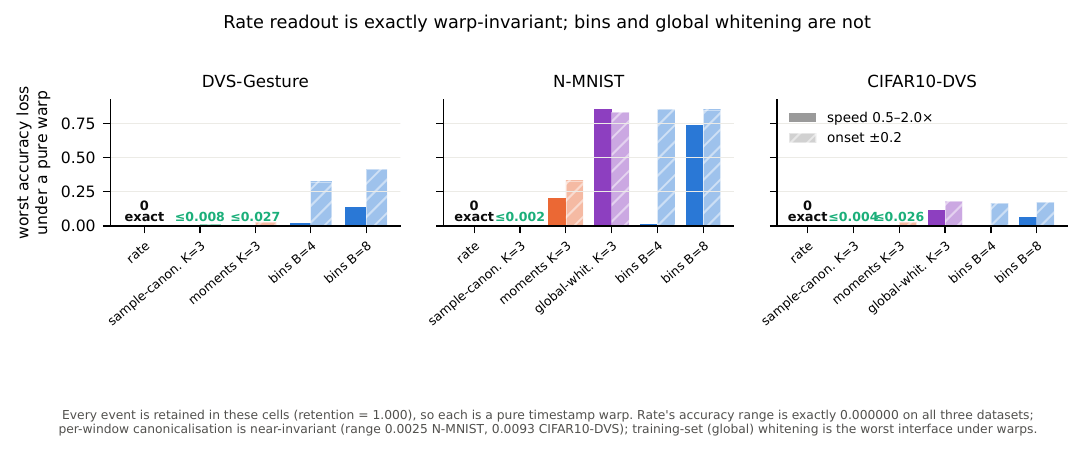}
\caption{Worst accuracy loss under pure (retained-event) warps, three datasets $\times$ six
interfaces. Rate readout is exactly $0$ on all three. Per-window canonicalisation is
near-invariant. Binned interfaces and frozen training-set whitening are not.}
\label{fig:invariance}
\end{figure*}

\begin{figure*}[t]
\centering
\includegraphics[width=\textwidth]{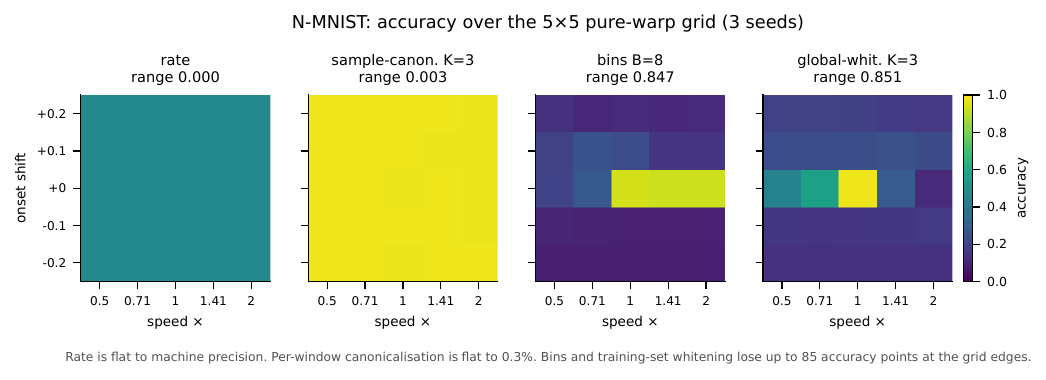}
\caption{N-MNIST accuracy surfaces over the $5\times5$ speed $\times$ onset grid. Rate is
flat; per-window canonicalisation is flat to $0.3\%$; bins and frozen whitening lose up to
$85$ accuracy points at the grid edges.}
\label{fig:grid}
\end{figure*}

Over a $5\times5$ speed $\times$ onset grid, \textbf{restricted to cells where every event is
retained} so that each cell is a pure timestamp warp, rate accuracy does not move at all: the
range is $0.000000$ on all three datasets, with identical predictions per seed and mean loss
differing by at most $5.2\times10^{-7}$, which is floating-point reduction order alone
(Figure~\ref{fig:invariance}, Table~\ref{tab:real}). This is the count-determinism result of
Corollary~\ref{cor:count} holding on real sensor data rather than on a constructed family, and
it is a stronger statement than the theory section claims, which predicts invariance of counts
but not of the trained head's predictions.

The conditions are checkable and all of them are required: retained-event warps,
\texttt{count} encoding, fp32, leak-free modular reset, positive bias-free spatial
convolutions, and fixed event and spatial bin counts. Dropping any one --- leak, bf16, or a
concave per-bin encoding such as $\log(1+x)$ --- breaks the exactness.

Per-window canonicalised moments are near-invariant, with ranges $0.0240$, $0.0025$ and
$0.0093$, consistent with Remark~\ref{rem:disc}. Binned interfaces lose up to $0.85$. Frozen
training-set whitening, the reading of Theorem~\ref{thm:equi}(ii) that estimates the warp once
on the training population, is the \emph{worst} interface on the grid: it loses $0.851$ on
N-MNIST, worse than bins. A frozen transform cannot track a test-time warp, which is why
Theorem~\ref{thm:equi}(ii) is stated with a per-window estimator.

\begin{table*}[t]
\centering\small
\caption{Real data. Native test accuracy (mean$\pm$sd over 3 seeds) and the accuracy range over
the retained-event warp grid; smaller range means more invariant. Chance is $0.091$, $0.100$,
$0.100$. The last two rows are the two readings of Theorem~\ref{thm:equi}(ii);
\emph{global-whit.} was not run on DVS-Gesture.}
\label{tab:real}
\begin{tabular}{@{}lcccccc@{}}
\toprule
& \multicolumn{2}{c}{DVS-Gesture} & \multicolumn{2}{c}{N-MNIST}
& \multicolumn{2}{c}{CIFAR10-DVS}\\
\cmidrule(lr){2-3}\cmidrule(lr){4-5}\cmidrule(lr){6-7}
interface & acc. & range & acc. & range & acc. & range\\
\midrule
rate (width 1)        & $.610\pm.021$ & $\mathbf{.000000}$ & $.469\pm.178$ & $\mathbf{.000000}$ & $.289\pm.005$ & $\mathbf{.000000}$\\
bins $B{=}4$          & $.621\pm.007$ & $.3232$ & $.933\pm.004$ & $.8493$ & $\mathbf{.301\pm.020}$ & $.1640$\\
bins $B{=}8$          & $\mathbf{.648\pm.020}$ & $.4659$ & $.936\pm.005$ & $.8473$ & $.294\pm.022$ & $.1937$\\
moments $K{=}3$ (raw) & $.625\pm.015$ & $.0265$ & $.431\pm.235$ & $.3305$ & $.281\pm.005$ & $.0357$\\
sample-canon.\ $K{=}3$& $.619\pm.006$ & $.0240$ & $.972\pm.002$ & $\mathbf{.0025}$ & $.235\pm.005$ & $.0093$\\
global-whit.\ $K{=}3$ & --- & --- & $\mathbf{.975\pm.001}$ & $.8513$ & $.262\pm.004$ & $.1830$\\
\bottomrule
\end{tabular}
\end{table*}

\subsection{Moments cost no additional interface spikes}

Measured interface spikes per sample are identical \emph{to every printed digit} across all
interfaces, with relative spread $0.0\times10^{0}$: DVS-Gesture $9{,}432$ across 5 configs,
N-MNIST $29{,}010$ across 16 interfaces, CIFAR10-DVS $15{,}740$ across 16 interfaces
(Appendix~\ref{app:cost}). This confirms Lemma~\ref{lem:cost} and, equally important, acts as
the control that makes the accuracy comparisons meaningful: the SNN stage is provably held
fixed, so no accuracy difference can be attributed to a different front end. It is a statement
about traffic, not about energy; see Remark~\ref{rem:cost}.

\subsection{The accuracy advantage does not transfer}

\begin{figure*}[t]
\centering
\includegraphics[width=\textwidth]{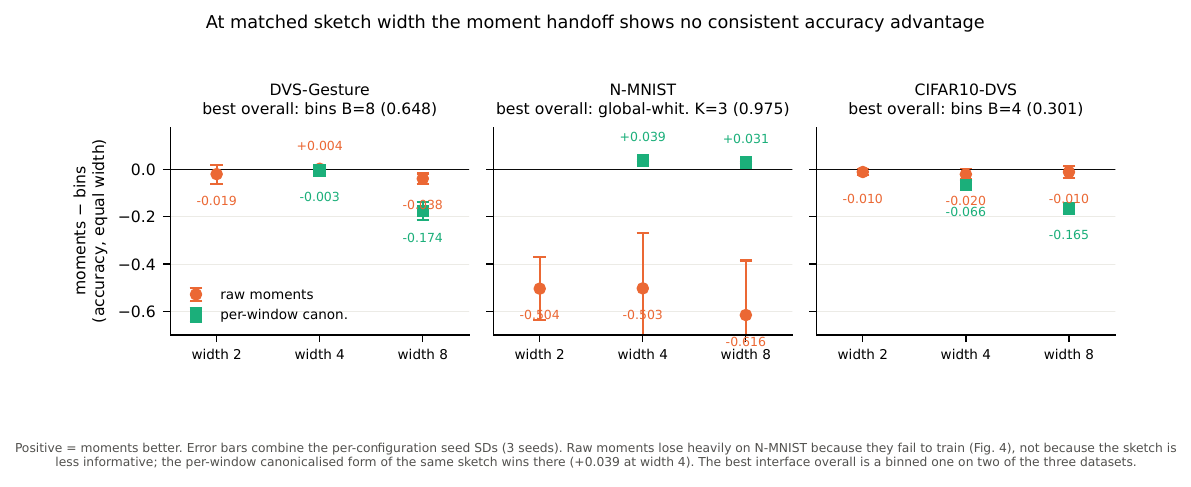}
\caption{Accuracy difference at matched sketch width, three seeds, same frozen front end;
positive means moments better. Raw moments lose heavily on N-MNIST because they fail to train
(Section~\ref{sec:confounds}), not because the sketch is less informative; the canonicalised
form of the same sketch wins there.}
\label{fig:matched}
\end{figure*}

The native operating points of Table~\ref{tab:real} are not at a common width: $K{=}3$ gives
four features per channel and $B{=}8$ gives eight, so native accuracy and matched-width
accuracy are separate comparisons and we report them separately.

At matched sketch width the ordering is dataset dependent (Figure~\ref{fig:matched},
Table~\ref{tab:matched}): $-0.038$ at width $8$ on DVS-Gesture, approximately $0$ on
CIFAR10-DVS, and $+0.039$ at width $4$ on N-MNIST but only in the canonicalised form. The best
interface overall is a binned one on two of the three datasets. One win, one loss, one
unresolved case.

\begin{table*}[t]
\centering\small
\caption{Matched-width accuracy difference, moments minus bins (positive $=$ moments better),
three seeds, same frozen front end. The N-MNIST raw row is dominated by a trainability
failure, not by sketch content.}
\label{tab:matched}
\begin{tabular}{@{}lcccl@{}}
\toprule
dataset & width 2 & width 4 & width 8 & best interface overall \\
\midrule
DVS-Gesture        & $-0.019$ & $+0.004$ & $-0.038$ & bins $B{=}8$ ($0.648$) \\
N-MNIST (raw)      & $-0.504$ & $-0.503$ & $-0.616$ & global-whit.\ $K{=}3$ ($0.975$) \\
N-MNIST (canon.)   & ---      & $+0.039$ & $+0.031$ & \\
CIFAR10-DVS        & $-0.010$ & $-0.020$ & $-0.010$ & bins $B{=}4$ ($0.301$) \\
\bottomrule
\end{tabular}
\end{table*}

The moment handoff buys warp robustness at no interface-traffic cost. It does not buy accuracy.

\subsection{Two confounds that bound every accuracy comparison}\label{sec:confounds}

\paragraph{Conditioning and trainability.} Unnormalised $t^k$ features are badly conditioned
and the head sometimes fails to train. On N-MNIST, with the \emph{same} frozen front end, rate
readout spans $0.632/0.496/0.279$ across the three seeds (sd $0.178$) and raw moments
$K{=}3$ span $0.274/0.701/0.317$ (sd $0.235$), while bins $B{=}8$ span $0.941/0.938/0.930$
(sd $0.005$) and the frozen-whitened moment code spans $0.9739/0.9748/0.9749$ (sd $0.0006$).
An accuracy comparison across representations is therefore partly a comparison of
trainability, which is precisely what the information-theoretic analysis of
Sections~\ref{sec:loses}--\ref{sec:moments} is \emph{not} about. Full per-seed figures are in
Appendix~\ref{app:cond}.

\paragraph{CIFAR10-DVS is underpowered.} All interfaces land at $0.24$--$0.30$ against roughly
$0.6$--$0.7$ in the literature. Our front end is deliberately small, frozen, and calibrated for
spike sparsity. Real differences could be masked at this operating point, so ``no difference on
CIFAR10-DVS'' is reported as \textbf{not resolved}, not as evidence of no effect.

\begin{figure*}[t]
\centering
\includegraphics[width=\textwidth]{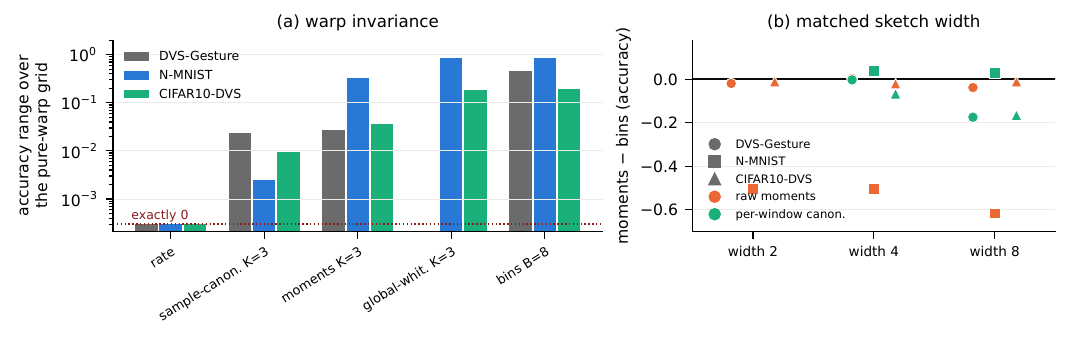}
\caption{Summary of the real-data result, one frozen front end shared by every interface.
Left: accuracy range over the retained-event warp grid, log scale; rate is exactly $0$ and is
drawn at the floor, per-window canonicalisation is near-invariant, and binned or
training-set-whitened interfaces are not. Right: accuracy difference at matched sketch width,
positive $=$ moments better.}
\label{fig:real}
\end{figure*}

\section{Discussion and limitations}\label{sec:limits}

\paragraph{(i) Moments are global.} A spurious event near $t{=}T$ enters $\varphi_k$ with
weight $\approx1$. With $40$ background events added to approximately $290$ signal events, raw
$K{=}3$ moments fall to $0.63$ while bins hold $0.76$; canonicalisation recovers part of the
loss, reaching $0.71$. The repository contains a post-submission reproduction on N-MNIST whose
direction agrees: canonicalisation increases sensitivity to added background events. A
bins-plus-moments sketch, or robust central moments, is the natural remedy and we have not
evaluated either.

\paragraph{(ii) Leak.} Proposition~\ref{prop:warp} argues against relying on leak to carry
timing, not against leak in general. Appendix~\ref{app:leak} shows leak costs the exact
invariance on all three datasets while its accuracy effect is dataset dependent, helping on
N-MNIST and hurting on the other two, and the N-MNIST gain is measured against the unstable
leak-free baseline of Section~\ref{sec:confounds}. We therefore keep the equivariance
prescription and draw no accuracy prescription.

\paragraph{(iii) Scope of the empirical validation.} We validate on three datasets with one
frozen front end shared by every interface. The invariance predictions transfer exactly under
the stated conditions; the accuracy advantage does not, and the best interface at matched width
is a binned one on two of the three. The two confounds of Section~\ref{sec:confounds} bound
these comparisons.

\paragraph{(iv) Depth and the leak bound.} As set out in Remark~\ref{rem:depth}, the
conditional-entropy consequence of Corollary~\ref{cor:leak} is established for a single neuron
and for a single sensor-driven layer, not for a deep front end with $\lambda>0$. The
count-determinism result that the impossibility theorem actually uses does compose with depth.

\paragraph{(v) Observation models.} As set out in Remark~\ref{rem:ceiling}, we make no claim
that convergence of the count image to the total-variation image implies an accuracy ceiling.
Deriving one requires an observation model linking counts to labels, which we do not assume.

\paragraph{(vi) Harder tasks.} All three datasets are classification. Whether the interface
functional matters more or less for dense prediction --- optical flow, segmentation, detection
--- where the head consumes a spatial field rather than a pooled vector, is open.

\section{Conclusion}\label{sec:conclusion}

We studied the SNN--ANN handoff as a finite-dimensional linear sketch of a point process, and
showed that rate readout can irreversibly discard motion direction even when the underlying
event stream preserves it: on the constructed families of Theorem~\ref{thm:blind} the
polarity-resolved count image is bit-identical across opposite directions, so every
rate-readout hybrid attains the risk of the constant predictor. The moment handoff retains
that temporal structure using a few additional registers and without increasing spike
communication. We established its affine time equivariance, through a triangular
representation of $\mathrm{Aff}(1)$, and showed that its truncation error follows polynomial
rather than piecewise-constant approximation.

Controlled exact-sensor constructions reproduce these properties to machine precision, and
evaluations on DVS-Gesture, N-MNIST and CIFAR10-DVS show what carries over to real event
streams. Those results also draw a distinction the theory does not. Rate readout preserves
invariance by discarding timing, and is bit-exactly invariant to retained-event warps on all
three datasets. Temporal moments instead retain timing that can be normalised under time
warps, and per-window canonicalisation is invariant to within the window discretisation.
This advantage does not guarantee higher classification accuracy on every dataset: at matched
width the ordering is dataset dependent, and the best interface overall is a binned one on two
of the three.

These findings motivate treating the interface representation and its width as explicit
architectural choices. Future work will examine learned spiking front-ends and task-adaptive
moment orders, to determine when the retained temporal information translates into improved
downstream performance.

\paragraph{Reproducibility.} Figure generators read only committed summary CSVs and recompute
nothing; protocol locks were recorded before any test result was viewed. Appendix~\ref{app:protocol}
gives the full protocol, and Appendices~\ref{app:grid}--\ref{app:cost} the supporting measurements.

\appendix

\section{Protocol and reproducibility}\label{app:protocol}

\paragraph{Shared protocol.} For each dataset, one leak-free multi-spike IF front end is
pretrained per seed and then frozen. Every interface representation trains only the same small
ANN head (one hidden layer) on the \emph{same} frozen spike trains. Checkpoints are selected on
validation data alone; the official test split is evaluated once per run. Three seeds,
\texttt{count} encoding, fp32. Per-dataset hyperparameters are in Table~\ref{tab:settings}.

\paragraph{Protocol locks.} Each dataset ran under a protocol lock recorded before any test
result was viewed:
\begin{itemize}\itemsep1pt
\item \texttt{PROTOCOL\_LOCK.md} (DVS-Gesture);
\item \texttt{PROTOCOL\_LOCK\_NMNIST.md} (N-MNIST);
\item \texttt{PROTOCOL\_LOCK\_CIFAR10DVS.md} (CIFAR10-DVS), produced by the
  validation-only ablation that fixed that dataset's channel widths and target rate.
\end{itemize}

\paragraph{Hardware and provenance.} All three suites come from a single result family: the
same machine (NVIDIA RTX 4500 Ada), the same torch/CUDA build and the same commit. No results
are pooled across hardware, so every number in Section~\ref{sec:real} is directly comparable.
The suite is 230 GPU jobs, approximately $55$ GPU-hours, with zero failed jobs.

\paragraph{Figure provenance.} All real-data figures are produced by a single generator that
reads committed summary CSVs and recomputes nothing. Per-dataset summaries live under
\texttt{runs/\allowbreak paper/\allowbreak summary/} for DVS-Gesture, and under \texttt{reports/nmnist/} and
\texttt{reports/cifar10dvs/} for the other two.

\paragraph{Conditions required for the exact invariance.} Retained-event warps;
\texttt{count} encoding; fp32; leak-free modular reset; positive bias-free spatial
convolutions; fixed event and spatial bin counts. Each is individually necessary: introducing
leak, switching to bf16, or replacing the per-bin encoding by a concave map such as
$\log(1+x)$ each break the bit-exactness.

\section{The warp grid in full}\label{app:grid}

Table~\ref{tab:grid} gives the accuracy range over the $5\times5$ speed $\times$ onset grid,
restricted to cells with retention exactly $1.000$. Smaller is more invariant.

\begin{table}[t]
\centering\small
\caption{Accuracy range over the retained-event warp grid, three seeds.
``---'' marks a configuration not run on that dataset.}
\label{tab:grid}
\begin{tabular}{@{}lccc@{}}
\toprule
interface & DVS-Gesture & N-MNIST & CIFAR10-DVS \\
\midrule
rate (width 1)          & $\mathbf{0.000000}$ & $\mathbf{0.000000}$ & $\mathbf{0.000000}$ \\
sample-canon.\ $K{=}3$  & $0.023990$ & $0.002533$ & $0.009333$ \\
moments $K{=}3$ (raw)   & $0.026515$ & $0.330500$ & $0.035667$ \\
bins $B{=}4$            & $0.323232$ & $0.849300$ & $0.164000$ \\
bins $B{=}8$            & $0.465909$ & $0.847300$ & $0.193667$ \\
global-whit.\ $K{=}3$   & ---        & $0.851333$ & $0.183000$ \\
\bottomrule
\end{tabular}
\end{table}

Onset shift alone costs bins $-0.410$ on DVS-Gesture, $-0.849$ on N-MNIST and $-0.176$ on
CIFAR10-DVS, which is the empirical counterpart of Theorem~\ref{thm:equi}(iii): no function of
a histogram can implement a shift.

\section{Moment order}\label{app:order}

\begin{figure*}[tb]
\centering
\includegraphics[width=\textwidth]{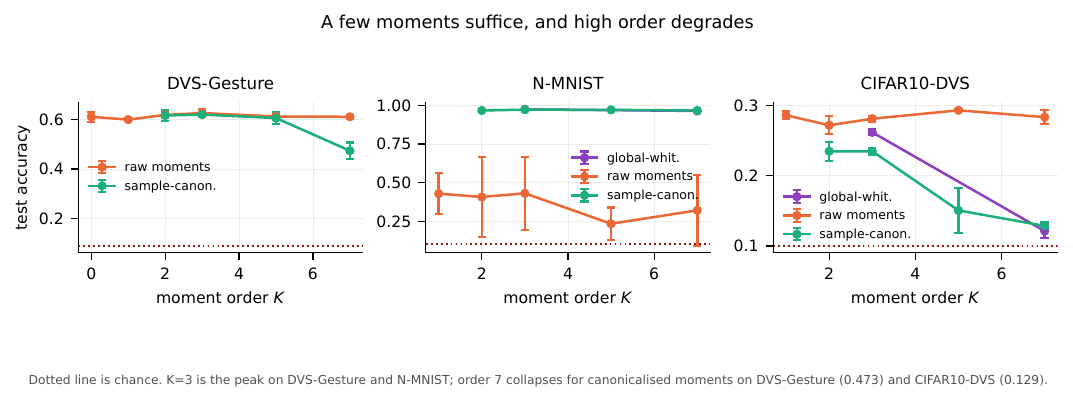}
\caption{Accuracy versus moment order $K$ at fixed protocol, all three datasets.}
\label{fig:order}
\end{figure*}

Order $K{=}3$ is the peak on DVS-Gesture and N-MNIST (Table~\ref{tab:order}). High order
degrades, and on two datasets it collapses: per-window canonicalised moments reach $0.4735$ at
$K{=}7$ on DVS-Gesture and $0.1287$ on CIFAR10-DVS, the latter close to chance. This is
consistent with the existence of a useful order $K^\star(n)$ in \eqref{eq:kstar}, and it adds a
real failure mode that the approximation theory alone does not predict.

\begin{table}[t]
\centering\small
\caption{Per-window canonicalised moments, accuracy by order (mean over 3 seeds).}
\label{tab:order}
\begin{tabular}{@{}lcccc@{}}
\toprule
dataset & $K{=}2$ & $K{=}3$ & $K{=}5$ & $K{=}7$ \\
\midrule
DVS-Gesture & $0.6149$ & $\mathbf{0.6187}$ & $0.6048$ & $0.4735$ \\
N-MNIST     & $0.9670$ & $\mathbf{0.9724}$ & $0.9712$ & $0.9670$ \\
CIFAR10-DVS & $0.2350$ & $0.2350$ & $0.1507$ & $0.1287$ \\
\bottomrule
\end{tabular}
\end{table}

\paragraph{Conditioning as a function of order.} The design-matrix condition number of the
interface basis grows with $K$ at a rate that depends strongly on the basis
(Table~\ref{tab:cond}). The growth is not constant within a basis and spans four orders of
magnitude across bases, which is why Remark~\ref{rem:budget} presents logarithmic order scaling
as a heuristic rather than as a theorem: the two-sided geometric hypothesis on the estimation
penalty $c_K$ is not established by these measurements, and the condition number is in any case
not $c_K$.

\begin{table}[t]
\centering\footnotesize
\caption{Median design-matrix condition number by basis and order, measured on interface
features. Provenance: repository artifact \texttt{spectra.csv}.}
\label{tab:cond}
\setlength{\tabcolsep}{4pt}
\begin{tabular}{@{}lccc@{}}
\toprule
basis & $K{=}1$ & $K{=}3$ & $K{=}7$ \\
\midrule
raw monomial                        & $1.31\times10^{3}$ & $1.71\times10^{8}$ & $2.03\times10^{15}$ \\
raw Legendre                        & $5.53$             & $4.09\times10^{4}$ & $3.89\times10^{11}$ \\
canonicalised Legendre (unclipped)  & $1.48$             & $44.2$             & $5.42\times10^{3}$ \\
canonicalised Legendre (clipped)    & $1.43$             & $11.0$             & $50.4$ \\
\bottomrule
\end{tabular}
\end{table}

\section{Leak ablation on real data}\label{app:leak}

\begin{figure*}[tb]
\centering
\includegraphics[width=\textwidth]{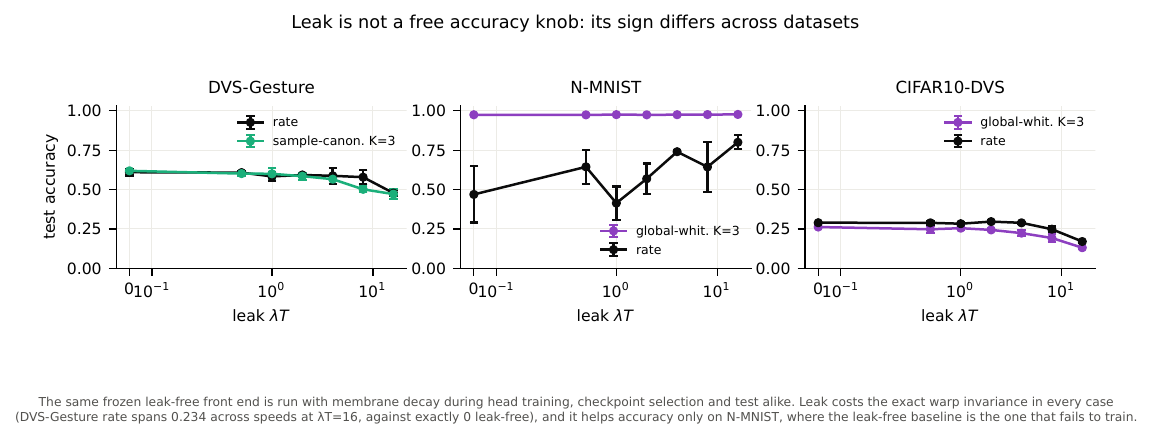}
\caption{Leak ablation, all three datasets. Leak costs the exact invariance everywhere; its
accuracy effect is dataset dependent.}
\label{fig:leakfig}
\end{figure*}

Leak costs the exact invariance on every dataset: at $\lambda T{=}16$ on DVS-Gesture, rate
readout spans $0.234$ across speeds, against exactly $0$ leak-free. This supports
Proposition~\ref{prop:warp}. Its effect on accuracy, however, runs in both directions
(Table~\ref{tab:leak}): leak helps on N-MNIST and hurts on the other two, and the N-MNIST gain
is measured against the unstable leak-free baseline of Section~\ref{sec:confounds}. We keep the
conclusion ``leak-free preserves equivariance'' and draw no accuracy conclusion.

\begin{table}[t]
\centering\small
\caption{Accuracy at $\lambda T{=}0$ and $\lambda T{=}16$.}
\label{tab:leak}
\begin{tabular}{@{}lcc@{}}
\toprule
dataset & rate, $\lambda T\!:0\to16$ & canon./global $K{=}3$, $\lambda T\!:0\to16$ \\
\midrule
DVS-Gesture & $0.610\to0.477$ & $0.619\to0.471$ \\
N-MNIST     & $0.469\to0.800$ & $0.975\to0.977$ \\
CIFAR10-DVS & $0.289\to0.170$ & $0.262\to0.131$ \\
\bottomrule
\end{tabular}
\end{table}

\section{Conditioning and the trainability confound}\label{app:cond}

\begin{table}[t]
\centering\small
\caption{N-MNIST per-seed test accuracy, same frozen front end.}
\label{tab:seedspread}
\begin{tabular}{@{}lcccc@{}}
\toprule
interface & seed 0 & seed 1 & seed 2 & sd \\
\midrule
rate (width 1)          & $0.6323$ & $0.4955$ & $0.2786$ & $0.1783$ \\
moments $K{=}3$ (raw)   & $0.2738$ & $0.7012$ & $0.3165$ & $0.2354$ \\
bins $B{=}8$            & $0.9407$ & $0.9376$ & $0.9304$ & $0.0052$ \\
global-whit.\ $K{=}3$   & $0.9739$ & $0.9748$ & $0.9749$ & $0.0005$ \\
\bottomrule
\end{tabular}
\end{table}

The spread in Table~\ref{tab:seedspread} is a property of the \emph{head's optimisation},
not of the sketch's information content: the front end and its spike trains are identical
across the four rows. Any
matched-width accuracy comparison involving an unnormalised monomial basis therefore carries
this confound, and we state it rather than selecting the favourable seed.

\begin{figure*}[!t]
\centering
\includegraphics[width=0.78\textwidth]{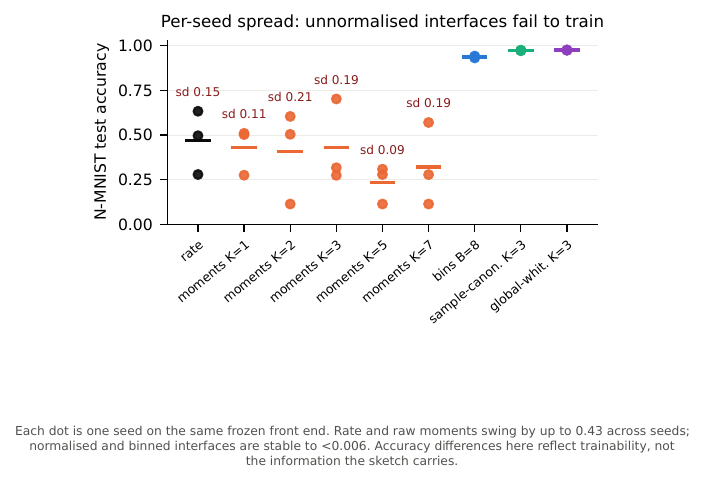}
\caption{N-MNIST per-seed test accuracy with the same frozen front end. Unnormalised monomial
features are badly conditioned and the head sometimes fails to train; normalised ones are
stable.}
\label{fig:cond}
\end{figure*}

\section{Interface cost measurement}\label{app:cost}

Measured interface spikes per sample agree to every printed digit across all interfaces, with
relative spread $0.0\times10^{0}$: DVS-Gesture $9{,}432$ over 5 configurations, N-MNIST
$29{,}010$ over 16 interfaces, CIFAR10-DVS $15{,}740$ over 16 interfaces. This is the
measurement behind Lemma~\ref{lem:cost} and the control for every accuracy comparison in
Section~\ref{sec:real}. As stated in Remark~\ref{rem:cost}, it concerns interface traffic and
not energy: the $K{+}1$ registers and their additions are additional state and arithmetic.

\begin{figure*}[!t]
\centering
\includegraphics[width=0.62\textwidth]{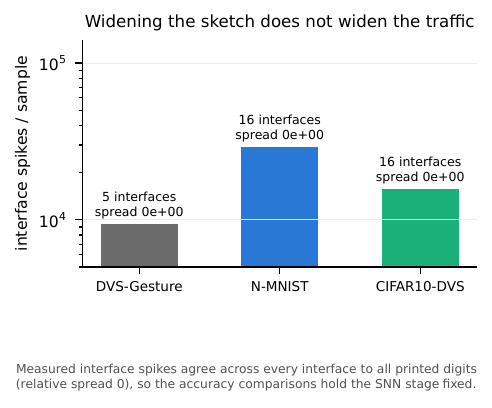}
\caption{Measured interface spikes per sample, identical across all interfaces on each
dataset.}
\label{fig:costfig}
\end{figure*}


\begin{thebibliography}{99}\small\setlength{\itemsep}{1pt}

\bibitem{lichtsteiner2008}
P.~Lichtsteiner, C.~Posch, and T.~Delbruck,
``A 128$\times$128 120\,dB 15\,$\mu$s latency asynchronous temporal contrast vision sensor,''
\emph{IEEE J. Solid-State Circuits}, vol.~43, no.~2, pp.~566--576, 2008.

\bibitem{gallego2022}
G.~Gallego \emph{et al.},
``Event-based vision: A survey,''
\emph{IEEE Trans. Pattern Anal. Mach. Intell.}, vol.~44, no.~1, pp.~154--180, 2022.

\bibitem{lee2020spikeflownet}
C.~Lee, A.~K. Kosta, A.~Z. Zhu, K.~Chaney, K.~Daniilidis, and K.~Roy,
``Spike-FlowNet: Event-based optical flow estimation with energy-efficient hybrid neural
networks,'' in \emph{Proc. Eur. Conf. Comput. Vis. (ECCV)}, 2020, pp.~366--382.

\bibitem{kugele2021hybrid}
A.~Kugele, T.~Pfeil, M.~Pfeiffer, and E.~Chicca,
``Hybrid SNN-ANN: Energy-efficient classification and object detection for event-based
vision,'' in \emph{DAGM German Conf. Pattern Recognition}, 2021, pp.~297--312.

\bibitem{kosta2023adaptive}
A.~K. Kosta and K.~Roy,
``Adaptive-SpikeNet: Event-based optical flow estimation using spiking neural networks with
learnable neuronal dynamics,'' in \emph{IEEE Int. Conf. Robot. Autom. (ICRA)}, 2023,
pp.~6021--6027.

\bibitem{biswas2024halsie}
S.~D. Biswas \emph{et al.},
``HALSIE: Hybrid approach to learning segmentation by simultaneously exploiting image and
event modalities,'' in \emph{IEEE/CVF Winter Conf. Appl. Comput. Vis. (WACV)}, 2024,
pp.~5952--5962.

\bibitem{miskowicz2018}
M.~Miskowicz, Ed., \emph{Event-Based Control and Signal Processing}.
Boca Raton, FL: CRC Press, 2018.

\bibitem{moser2019quasi}
B.~A. Moser and M.~Lunglmayr,
``On quasi-isometry of threshold-based sampling,''
\emph{IEEE Trans. Signal Process.}, vol.~67, no.~14, pp.~3832--3841, 2019.

\bibitem{rueckauer2017}
B.~Rueckauer, I.-A. Lungu, Y.~Hu, M.~Pfeiffer, and S.-C. Liu,
``Conversion of continuous-valued deep networks to efficient event-driven networks for image
classification,'' \emph{Front. Neurosci.}, vol.~11, p.~682, 2017.

\bibitem{gehrig2019est}
D.~Gehrig, A.~Loquercio, K.~G. Derpanis, and D.~Scaramuzza,
``End-to-end learning of representations for asynchronous event-based data,''
in \emph{Proc. IEEE/CVF Int. Conf. Comput. Vis. (ICCV)}, 2019, pp.~5633--5643.

\bibitem{fang2021plif}
W.~Fang, Z.~Yu, Y.~Chen, T.~Masquelier, T.~Huang, and Y.~Tian,
``Incorporating learnable membrane time constant to enhance learning of spiking neural
networks,'' in \emph{Proc. IEEE/CVF Int. Conf. Comput. Vis. (ICCV)}, 2021, pp.~2661--2671.

\bibitem{davies2018loihi}
M.~Davies \emph{et al.},
``Loihi: A neuromorphic manycore processor with on-chip learning,''
\emph{IEEE Micro}, vol.~38, no.~1, pp.~82--99, 2018.

\bibitem{trefethen2013}
L.~N. Trefethen, \emph{Approximation Theory and Approximation Practice}.
Philadelphia, PA: SIAM, 2013.

\bibitem{devore1993}
R.~A. DeVore and G.~G. Lorentz, \emph{Constructive Approximation}.
Berlin: Springer, 1993.

\bibitem{zhu2018evflownet}
A.~Z. Zhu, L.~Yuan, K.~Chaney, and K.~Daniilidis,
``EV-FlowNet: Self-supervised optical flow estimation for event-based cameras,''
in \emph{Proc. Robotics: Science and Systems (RSS)}, 2018.

\bibitem{lagorce2017hots}
X.~Lagorce, G.~Orchard, F.~Galluppi, B.~E. Shi, and R.~B. Benosman,
``HOTS: A hierarchy of event-based time-surfaces for pattern recognition,''
\emph{IEEE Trans. Pattern Anal. Mach. Intell.}, vol.~39, no.~7, pp.~1346--1359, 2017.

\bibitem{sironi2018hats}
A.~Sironi, M.~Brambilla, N.~Bourdis, X.~Lagorce, and R.~Benosman,
``HATS: Histograms of averaged time surfaces for robust event-based object classification,''
in \emph{Proc. IEEE Conf. Comput. Vis. Pattern Recognit. (CVPR)}, 2018, pp.~1731--1740.

\bibitem{lazar2004perfect}
A.~A. Lazar and L.~T. T\'oth,
``Perfect recovery and sensitivity analysis of time encoded bandlimited signals,''
\emph{IEEE Trans. Circuits Syst. I}, vol.~51, no.~10, pp.~2060--2073, 2004.

\bibitem{adam2020multichannel}
K.~Adam, A.~Scholefield, and M.~Vetterli,
``Sampling and reconstruction of bandlimited signals with multi-channel time encoding,''
\emph{IEEE Trans. Signal Process.}, vol.~68, pp.~1105--1119, 2020.

\bibitem{amir2017dvsgesture}
A.~Amir \emph{et al.},
``A low power, fully event-based gesture recognition system,'' in
\emph{Proc. IEEE Conf. Comput. Vis. Pattern Recognit. (CVPR)}, 2017, pp.~7243--7252.

\bibitem{orchard2015nmnist}
G.~Orchard, A.~Jayawant, G.~K. Cohen, and N.~Thakor,
``Converting static image datasets to spiking neuromorphic datasets using saccades,''
\emph{Front. Neurosci.}, vol.~9, p.~437, 2015.

\bibitem{li2017cifar10dvs}
H.~Li, H.~Liu, X.~Ji, G.~Li, and L.~Shi,
``CIFAR10-DVS: An event-stream dataset for object classification,''
\emph{Front. Neurosci.}, vol.~11, Art.~no.~309, 2017,
doi: 10.3389/fnins.2017.00309.

\bibitem{neftci2019surrogate}
E.~O. Neftci, H.~Mostafa, and F.~Zenke,
``Surrogate gradient learning in spiking neural networks,''
\emph{IEEE Signal Process. Mag.}, vol.~36, no.~6, pp.~51--63, 2019.

\end{thebibliography}
\end{document}